\documentclass[10pt,twocolumn,letterpaper]{article}

\usepackage[pagenumbers]{cvpr}

\usepackage{stfloats}
\usepackage{algorithm}
\usepackage{algpseudocode}

\usepackage{cuted} 

\usepackage{currfile} 

\usepackage{caption} 

\definecolor{cvprblue}{rgb}{0.21,0.49,0.74}
\usepackage{graphicx,capt-of,lipsum,float}
\usepackage[pagebackref,breaklinks,colorlinks,allcolors=cvprblue]{hyperref}

\def\confName{CVPR}
\def\confYear{2027}

\title{Find, Fix, Reason: A Motion-Guided Agentic Framework \\
with Reflective Verification for Traffic Accident Detection and Understanding \\
in Low-Quality Videos}

\author{
Tianze Yu$^{1}$,
Xiaowei Mao$^{2}$,
Shengnan Guo$^{2,3}$,
Yuting Wu$^{2}$,
Huaiyu Wan$^{2,4}$\\
$^{1}$Tsinghua University \qquad
$^{2}$Beijing Jiaotong University\\
$^{3}$Key Laboratory of Big Data \& Artificial Intelligence in Transportation, Ministry of Education\\
$^{4}$Beijing Key Laboratory of Traffic Data Mining and Embodied Intelligence
}

\begin{document}
\maketitle
\begin{abstract}
Traffic accident detection and understanding in low-quality surveillance videos face two challenges: subtle events involving distant vehicles are easily overlooked, and errors in vehicle segmentation and tracking can mislead vision-language models (VLMs). We present a motion-guided agentic framework that finds potentially involved vehicles, reconstructs their motion evidence, and determines what happened, when, and where. Graph-based tracking first links vehicle observations across frames, while motion and interaction cues identify candidates for closer inspection. The framework then verifies vehicle masks and reconstructs incomplete or incorrectly associated tracks. A VLM combines the original video, vehicle annotations, and reconstructed trajectories to identify accident participants and types, before examining the relevant time interval in detail to determine the accident frame and location. Through reflective verification, the VLM also checks vehicle masks during reasoning and flags errors that require further track reconstruction and candidate selection. This allows the framework to revise the motion evidence supporting its accident interpretation. Experiments on videos from the public ACCIDENT benchmark demonstrate improved accident understanding and more accurate temporal and spatial localization compared with the evaluated baselines.
\end{abstract}    
\section{Introduction}
\label{sec:introduction}

\begin{figure}[!t]
    \centering
    \includegraphics[width=\columnwidth]{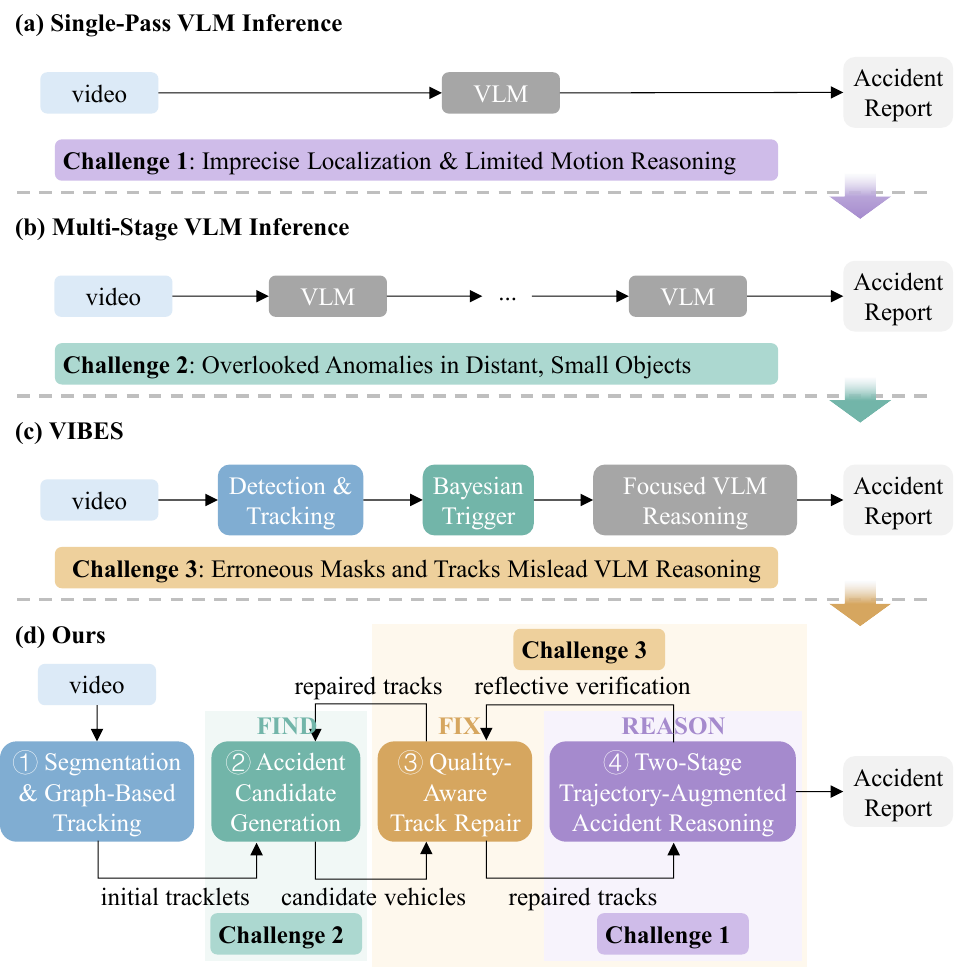}
    \caption{\textbf{Representative traffic-video reasoning paradigms and three challenges.} (a) Single-pass VLM: imprecise localization and limited motion reasoning (C1). (b) Multi-stage VLM~\cite{tatematsu2026multistage}: risk of missing distant anomalies (C2). (c) VIBES~\cite{mao2026vibes}: potentially misleading masks and tracks (C3). (d) Ours: candidate generation (\textbf{FIND}, C2), quality-aware track repair with reflective verification (\textbf{FIX}, C3), and trajectory-augmented accident reasoning (\textbf{REASON}, C1).}
    \label{fig:related_paradigms}
\end{figure}

Video-based traffic accident detection (V-TAD) seeks to recognize accident events in video~\cite{fang2024trafficsurvey,yao2023dota,zheng2025vlmsurvey}, while traffic accident understanding (TAU) additionally asks \emph{which} objects were involved, \emph{how} they interacted, and \emph{when and where} the collision occurred~\cite{liang2025crashchat,sheng2026safeplug,kim2025vruaccident,zhang2025seeunsafe}. Such information is important for interpreting fixed-camera traffic-surveillance footage. The ACCIDENT benchmark~\cite{picek2026accident} evaluates not only accident recognition but also temporal and spatial localization and collision-type classification. Recent vision-language models (VLMs) and traffic-specific methods support accident descriptions, grounding, and higher-level reasoning~\cite{bai2025qwen3vl,liang2025crashchat,sheng2026safeplug,zhou2026aitp}. Nevertheless, low-quality surveillance footage remains challenging: small distant vehicles, compression artifacts, occlusion, and motion blur can obscure the visual evidence needed to detect and explain a collision.

Figure~\ref{fig:related_paradigms} connects three representative inference paradigms to complementary challenges. \textbf{First, single-pass VLM inference} directly predicts accident attributes from video, but coarse temporal sampling and weak fine-grained motion perception can hinder precise impact-frame localization and interaction understanding~\cite{hong2025motionbench,sun2026motionasprompt,huang2024vtimellm}.
\textbf{Second, multi-stage VLM inference} can progressively
refine event time and location, as in Tatematsu
\emph{et al.}~\cite{tatematsu2026multistage},
yet repeated reasoning over visually salient objects
may still overlook accidents involving distant, small vehicles.
\textbf{Third, candidate-focused inference}, exemplified by
VIBES~\cite{mao2026vibes}, uses kinematics-guided Bayesian
triggers to focus VLM reasoning on potential expressway
anomalies. However, candidate selection relies on upstream
detection and tracking, which can be unreliable in low-quality
videos. 
Occlusions, missed detections, and incorrect associations
can corrupt tracks (temporally linked vehicle observations)
~\cite{cao2023ocsort,zhang2022bytetrack},
undermining candidate selection and downstream reasoning.
These limitations motivate integrating candidate
generation, reliable motion evidence, and iterative track
verification within a unified framework.

We address these coupled challenges with a \emph{motion-guided agentic framework with reflective verification} (Fig.~\ref{fig:related_paradigms}(d)). Framewise segmentation and graph-based multi-object tracking first construct vehicle tracklets while preserving earlier masklet associations. To tackle \emph{Challenge 2}, \textbf{FIND} selects accident candidates using moving-to-stationary transitions, time-to-collision and overlap patterns, and trajectory endpoint outliers, followed by graph-based expansion to include related vehicles. To address \emph{Challenge 3}, \textbf{FIX} uses a Quality-Aware Track Reconstruction Agent (QTRA) to verify and reconstruct selected tracks, with component-level rollback when existing associations are unreliable. To address \emph{Challenge 1}, \textbf{REASON} employs an Accident Reasoning and Localization Agent (ARLA) that integrates original video, mask-and-ID annotations, and trajectory visualizations for coarse-to-fine accident inference. Crucially, ARLA can flag erroneous masks in a shared ledger, triggering renewed reconstruction and candidate generation. Thus, \emph{tracks support VLM reasoning, and VLM reasoning helps repair tracks}.

Our main contributions are summarized as follows:
\begin{itemize}
    \item \textbf{Motion-Guided Agentic Framework with Reflective Verification.} We integrate graph-based tracking, candidate selection, quality-aware reconstruction, and coarse-to-fine reasoning. A shared ledger and retained masklet-level representations support iterative correction rather than irreversible early tracking decisions.

    \item \textbf{Accident Candidate Generation.} We combine moving-to-stationary transitions, TTC--overlap pairwise ranking, and trajectory endpoint outliers with graph-based expansion to prioritize potentially involved vehicles while preserving fallback coverage.

    \item \textbf{Bidirectional Track--VLM Reasoning and Refinement.} Reconstructed masks and trajectories provide explicit object-level motion evidence for accident interpretation and localization; VLM-identified mask errors feed back into quality-aware rollback and track reconstruction.

    \item \textbf{Experimental Evaluation.} On an identical 50-video subset of ACCIDENT, our method achieves $\mathrm{ACC}_{S}=0.8506$, compared with $0.6128$ for direct Qwen3.8-Max inference and $0.5973$ for our reproduction of the first-place
    method on the ACCIDENT benchmark by Tatematsu
    \emph{et al.}~\cite{tatematsu2026multistage}. Ablations and case studies demonstrate the contributions of candidate generation, quality-aware reconstruction, and trajectory visualization.
\end{itemize}
\section{Related Work}
\label{sec:related_work}

\subsection{Video-Based Traffic Accident Detection and Understanding}
\label{sec:related_traffic_accident}

Early video anomaly detectors learn normal dynamics or weakly supervised anomaly scores~\cite{liu2018futureframe,sultani2018realworld}, while traffic-specific work models road-user motion and accident anticipation~\cite{chan2016anticipating,yao2023dota,fang2024trafficsurvey}. Such methods can identify unusual behavior, but event detection alone does not explain which vehicles collided, how they interacted, or precisely when and where contact occurred. The ACCIDENT benchmark~\cite{picek2026accident} explicitly evaluates fine-grained accident attributes. Vision-language methods extend recognition toward semantic interpretation: VadCLIP and Holmes-VAU~\cite{wu2024vadclip,zhang2025holmesvau} study anomalies; SeeUnsafe, CrashChat, and VRU-Accident~\cite{zhang2025seeunsafe,liang2025crashchat,kim2025vruaccident} address accident analysis or evaluation; and SafePLUG and AITP~\cite{sheng2026safeplug,zhou2026aitp} investigate grounding and responsibility. Multi-stage reasoning~\cite{tatematsu2026multistage,ayesha2025cirs} and VIBES's far-field candidate focus~\cite{mao2026vibes} further structure inference. Despite these advances, fine-grained accident understanding
and localization remain challenging in low-quality videos,
where prolonged missed detections, erroneous masks, and
incorrect trajectories can distort object-level motion evidence.
Such errors can affect candidate selection and, if left
uncorrected, mislead downstream accident reasoning.

\subsection{Motion-Aware and Object-Centric Video Understanding}
\label{sec:related_motion_reasoning}

MVBench, TempCompass, and MotionBench~\cite{li2024mvbench,liu2024tempcompass,hong2025motionbench} expose limitations in video temporal and fine-grained motion reasoning. For collisions, accurately interpreting a brief heading change or interaction requires distinguishing genuine temporal motion from similar-looking sampled frames.
Motion-aware encoding~\cite{zhao2025ema} and moment
grounding~\cite{huang2024vtimellm,ren2024timechat}
address motion understanding and temporal localization,
respectively.
Object-centric models ground video reasoning in specific entities or masks~\cite{yuan2025videorefer,munasinghe2025videoglamm,deng2025groundmore,hong2026virst}, while Motion-as-Prompt and STEMO-Track~\cite{sun2026motionasprompt,cao2026stemotrack} expose trajectory evidence that can supplement sparsely sampled frames. Yet erroneous masks and incorrect tracks can distort motion evidence and mislead downstream reasoning; existing tracking~\cite{zhang2022bytetrack,cao2023ocsort,karaev2024cotracker} and video object segmentation~\cite{cheng2022xmem,yang2022deaot,cheng2024cutie,ravi2025sam2} do not provide accident-reasoning-driven correction. In contrast, our framework links track repair and VLM reasoning through bidirectional feedback.

\clearpage
\twocolumn[{
    \begin{minipage}{\textwidth}
    \centering
    \captionsetup{hypcap=false}
      \includegraphics[width=\textwidth]{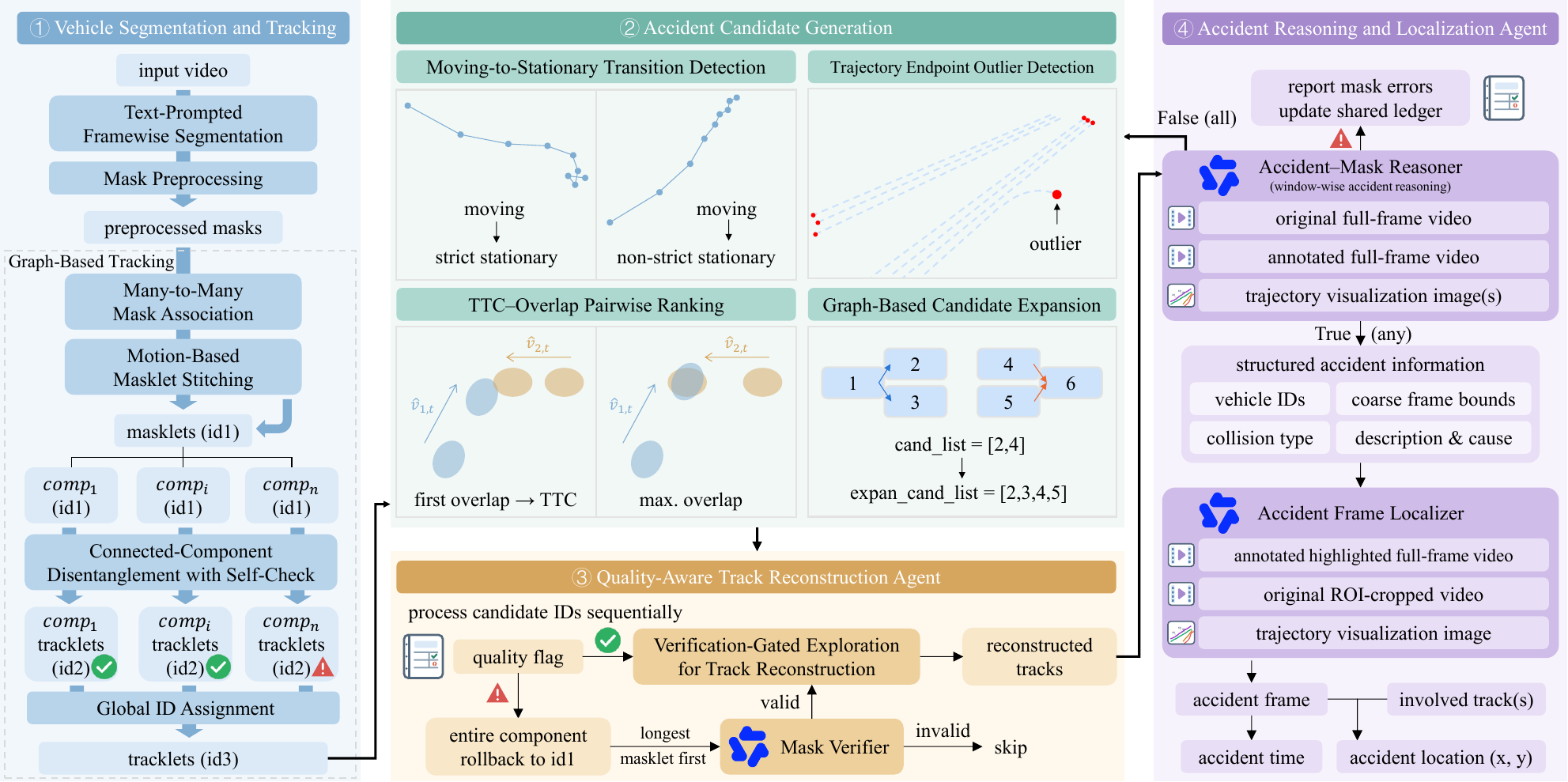}
      \captionof{figure}{
      Overview of the agentic framework.
      Vehicle Segmentation and Tracking first constructs tracklet-level
      vehicle trajectories from framewise masks.
      Accident Candidate Generation prioritizes potentially involved
      vehicles for subsequent analysis.
      QTRA performs quality-dependent rollback, verification, and
      track reconstruction.
      ARLA uses video and trajectory evidence to infer accident
      information, localize the collision, and report mask errors
      to a shared ledger.
      }
      \label{fig:method_overview}
      \end{minipage}
      \vspace{1em}
}]

\section{Methodology}
\label{sec:methodology}

\subsection{Overview}
\label{sec:method_overview}

We develop a motion-guided agentic framework for traffic accident
 detection and understanding in low-quality surveillance videos. As
illustrated in Fig.~\ref{fig:method_overview}, the framework integrates
four stages: (i) vehicle segmentation and tracking, (ii) accident
candidate generation, (iii) quality-aware track reconstruction, and
(iv) accident reasoning and localization. Rather than requiring
perfect perception before reasoning, the framework maintains
a shared record of masklet and tracklet graph structures.
Candidate generation
prioritizes vehicles with suspicious motion or interactions; a track
reconstruction agent then repairs their trajectories before a reasoning
agent analyzes the video. When the reasoning agent identifies unreliable
masks, its feedback updates the shared record and can
trigger reflective verification through renewed
reconstruction and inference.
Further technical details are provided in the supplementary material.

\paragraph{Shared representation.}
The central data structure is a mutable ledger $\mathcal{L}$
with the following fields:

\noindent
\texttt{id1}, \texttt{rep\_id}, \texttt{id2},
\texttt{id3}, \texttt{id4}, \texttt{error},
\texttt{proc}, \texttt{res}.

The \texttt{error} field (quality flag) indicates whether an issue exists
(\texttt{True}/\texttt{False});
\texttt{proc} indicates whether the entry has been processed
by VETR (\texttt{True}/\texttt{False});
and \texttt{res} records the processing result
(\texttt{conf} or \texttt{del}).

Four tracking ID levels are distinguished:
\begin{equation}
\begin{aligned}
\mathrm{id}_1\,(\text{masklet})
&\xrightarrow{\text{group}}
\mathrm{id}_2\,(\text{tracklet})\\
&\xrightarrow{\text{global indexing}}
\mathrm{id}_3\,(\text{tracklet})\\
&\xrightarrow{\text{reconstruct}}
\mathrm{id}_4\,(\text{track}).
\end{aligned}
\label{eq:identity_hierarchy}
\end{equation}

Multiple $\mathrm{id}_1$ masklets may form one $\mathrm{id}_2$
tracklet. A connected component is represented by
$\mathrm{rep\_id}$, the minimum $\mathrm{id}_1$ belonging to that
component. The pair $(\mathrm{rep\_id},\mathrm{id}_2)$ uniquely
corresponds to one global $\mathrm{id}_3$; thus, $\mathrm{id}_2$
and $\mathrm{id}_3$ describe the same tracklet, with
$\mathrm{id}_2$ assigned within each connected component
and $\mathrm{id}_3$ assigned globally.
For components that pass the quality checks, one reconstructed
$\mathrm{id}_4$ may combine multiple $\mathrm{id}_3$ tracklets.
Problematic components can instead be restored to their finer
$\mathrm{id}_1$ representation before reconstruction.
The ledger uses \texttt{conf} for confirmed associations and
\texttt{del} for removed entries. All agent-side corrections
are applied to the working $\mathrm{id}_4$ data and the shared
ledger, while the earlier representations are retained as
rollback references.

\subsection{Vehicle Segmentation and Tracking}
\label{sec:vehicle_tracking}

\begin{figure}[t]
  \centering
  \includegraphics[width=\columnwidth]{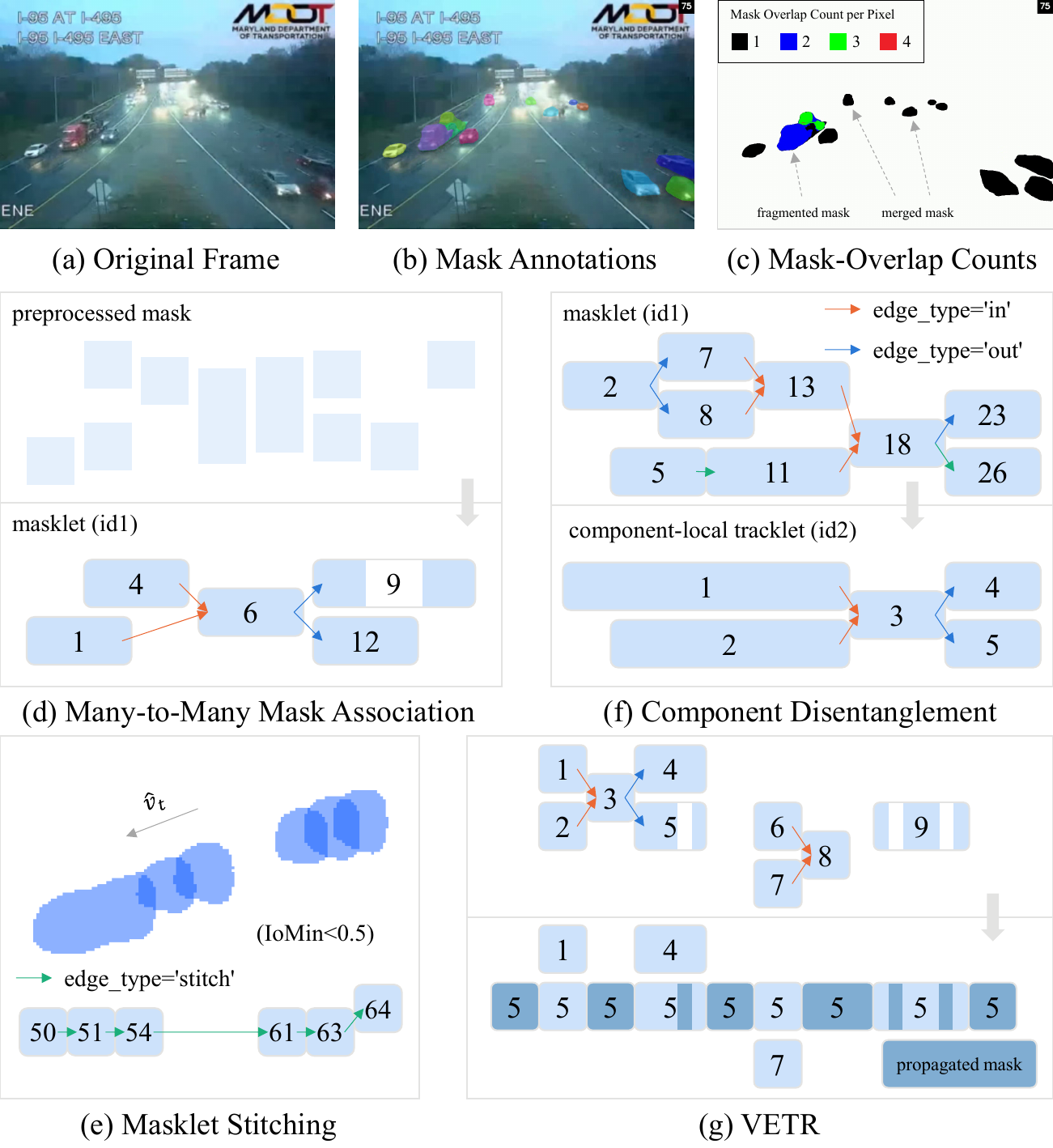}
  \caption{
  (a)--(c) Examples of segmentation errors.
  (d)--(f) Three main steps of Graph-Based Tracking.
  (g) Verification-Gated Exploration for Track Reconstruction (VETR).
  }
  \label{fig:track_examples}
\end{figure}

\paragraph{Text-Prompted Framewise Segmentation.}
For an input video $V=\{I_f\}_{f=1}^{F}$, we apply SAM3~\cite{carion2026sam3} frame by
frame using its text-prompted concept segmentation interface with the
prompt \texttt{vehicle}.
As shown in Fig.~\ref{fig:track_examples}(c), the resulting masks
may be fragmented, merged, or nested, including multi-level containment.

\paragraph{Many-to-Many Mask Association.}
We construct a directed graph to explicitly model mask splitting
and merging across consecutive frames. For masks $A$ and $B$ in
earlier and later frames, respectively, correspondences are
established using $\operatorname{IoMin}(A,B)$,
$|B\setminus A|/|A|$, and $|A\setminus B|/|B|$.
Transitions indicating mask coverage loss receive \texttt{out}
edges, while those indicating coverage gain receive \texttt{in}
edges. Masks with approximately consistent coverage inherit
the same masklet ID ($\mathrm{id}_1$).
A short history buffer tolerates one or two missed frames
to bridge detection gaps. The resulting graph captures
splitting and merging relationships among the initial
$\mathrm{id}_1$ masklets.

\paragraph{Motion-Based Masklet Stitching.}
Small, fast-moving objects in distant regions may exhibit
low $\operatorname{IoMin}$ across consecutive frames, failing
the association criterion of the preceding stage.
We first stitch motion-compatible masklets spanning at least
three frames. Masklets spanning only one or two frames are
then considered through a hypothesis-and-verification procedure,
allowing further extension when a candidate association is validated.
Successful associations are added to the existing graph as
\texttt{stitch} edges.

\paragraph{Connected-Component Disentanglement with Self-Check.}
The \texttt{in}/\texttt{out} relations are ambiguous due to
mask fragmentation, merging, and leakage.
We process each connected component independently to group
masklets ($\mathrm{id}_1$) into vehicle-specific tracklets
($\mathrm{id}_2$), aiming to eliminate fragmented masks while
retaining correct and merged masks.

The procedure consists of three stages:
(i) seed masklet selection using cluster-count peaks and
the Maximum Independent Set (MIS) algorithm;
(ii) multi-source BFS from the selected seeds to assign
tracklet IDs, with merging and branching handled
through shared ancestors while preserving \texttt{in}/\texttt{out}
relations; and
(iii) three self-checks to validate the results.
If any check fails, the corresponding ledger entries are
marked with \texttt{error=True}.

\paragraph{Global ID Assignment.}
Finally, each $(\mathrm{rep\_id},\mathrm{id}_2)$ pair
is assigned a unique video-level tracklet ID $(\mathrm{id}_3)$.

\subsection{Accident Candidate Generation}
\label{sec:candidate_generation}

Directly reasoning over every vehicle can dilute attention when
surveillance footage contains many objects and unreliable masks.
Instead, we generate a candidate set using three complementary cues,
followed by graph-based expansion to prioritize subsequent
track repair and accident reasoning.

\paragraph{Moving-to-Stationary Transition Detection (MSTD).}
To improve generalizability, MSTD avoids fixed speed thresholds.
In low-quality videos, mask jitter around stationary vehicles
often produces tangled, ball-of-yarn trajectories.
We segment trajectories at sharp heading changes and preliminarily
classify motion based on the number of frames per segment.
Since vehicles moving away from the camera may also exhibit
frequent sharp turns, we distinguish strict from non-strict
stationarity. Repeated trajectory points or intersecting/overlapping
trajectory segments indicate strict stationarity.
MSTD selects vehicles exhibiting transitions from motion
to strict stationarity.

\paragraph{TTC--Overlap Pairwise Ranking (TOPR).}
TOPR targets vehicle collisions from arbitrary directions.
We observe that approaching vehicles often exhibit decreasing
TTC and increasing maximum mask overlap ($\mathrm{IoMin}_{\max}$).
For each vehicle pair, we estimate motion and compute TTC
based on the first predicted mask overlap (first overlap),
and $\mathrm{IoMin}_{\max}$ based on the maximum predicted
mask overlap (max. overlap).
We extract three features:
(i) the length of the longest non-increasing subsequence (LNIS)
of TTC,
(ii) the weighted length of the longest non-decreasing
subsequence (LNDS) of $\mathrm{IoMin}_{\max}$, and
(iii) the maximum $\mathrm{IoMin}_{\max}$ value.
A weighted combination of these features ranks vehicle pairs,
and the top-$k$ pairs form the candidate set.

\paragraph{Trajectory Endpoint Outlier Detection (TEOD).}
We normalize trajectory endpoints by the video width and height
and apply DBSCAN~\cite{ester1996density} to the normalized coordinates.
Endpoints classified as noise are selected as accident candidates.
This cue captures unusual disappearance locations
that may not be captured by motion transitions or pairwise overlap.

\paragraph{Graph-Based Candidate Expansion.}
Let $\mathcal{C}_0=\mathcal{C}_{\mathrm{MSTD}}\cup
\mathcal{C}_{\mathrm{TOPR}}\cup\mathcal{C}_{\mathrm{TEOD}}$.
The final candidate set $\mathcal{C}$ expands $\mathcal{C}_0$
through typed relationships in the tracklet graph.
Tracklets sharing a merge/split structure are considered jointly,
since merged masks often arise when vehicles are in close proximity,
particularly during collisions.

\subsection{Quality-Aware Track Reconstruction Agent}
\label{sec:qtra}

The Quality-Aware Track Reconstruction Agent (QTRA) corrects selected
vehicle tracks before accident inference. Its tools are
Verification-Gated Exploration for Track Reconstruction (VETR) and a
VLM-based Mask Verifier (MV). Given an operation list, 
QTRA partitions the requested IDs into $\mathcal{S}_A$ and $\mathcal{S}_B$ based on the ledger's
\texttt{error} field (\texttt{False} and \texttt{True}, respectively).
For $\mathcal{S}_B$, the entire affected connected component is
rolled back to the saved $\mathrm{id}_1$ masklet graph, including
its topology and mask data.

QTRA first processes unprocessed IDs in $\mathcal{S}_A$
through VETR, which may also stitch or delete masklets from
problematic components. Restored masklets in $\mathcal{S}_B$
are then processed in descending order of tracklet length.
For each masklet, MV validates its largest-area mask using
three images: a highlighted full frame, an original ROI crop,
and an annotated ROI crop. MV returns whether the mask is valid.
Only valid, unprocessed masklets are passed to VETR;
invalid ones are skipped.
Finally, QTRA maps the originally requested ledger rows
to their current reconstructed track IDs $(\mathrm{id}_4)$
for forwarding to ARLA.

\paragraph{Verification-Gated Exploration for Track Reconstruction (VETR).}
VETR reconstructs each input tracklet or masklet through bidirectional exploration
and gap filling using SAM3 mask propagation.
During exploration, IoMin determines candidate tracklets for
association, while IoU decides whether to stitch them to the
current track or delete them (\texttt{conf}/\texttt{del}).
Propagation consistency is checked at regular intervals;
if any check fails, erroneous propagated masks are removed
and exploration in that direction terminates.
Finally, SAM3 propagation fills missing frames within
the reconstructed track, as illustrated in
Fig.~\ref{fig:track_examples}(g).

\subsection{Accident Reasoning and Localization Agent}
\label{sec:arla}

The Accident Reasoning and Localization Agent (ARLA) comprises an
Accident--Mask Reasoner (AMR) and an Accident Frame Localizer (AFL).
Both use structured, pseudocode-style prompts and complementary
video/trajectory representations.
AMR analyzes selected reconstructed tracks in consecutive temporal windows,
each containing the original video, a mask- and ID-annotated video,
and trajectory visualization images.
We formulate trajectory visualization as a minimum graph-coloring
problem to avoid overlapping trajectories while minimizing
the number of images.

\paragraph{Window-wise Accident and Mask Reasoning.}
For each temporal window, AMR predicts accident presence,
involved vehicle IDs, coarse collision-frame bounds,
collision type, description, and possible cause,
while identifying erroneous masks.
If an accident-involved vehicle has an invalid mask,
AMR reports no accident and flags the mask for correction.
Mask size errors set \texttt{error=True} in $\mathcal{L}$,
while non-vehicle masks are marked \texttt{res=del}.
AMR stops scanning once an accident is detected.

\paragraph{Paired-frame Video Representation.}
For AMR's full-frame videos, frames are supplied in adjacent pairs
to accommodate the VLM's paired-frame encoding.
This prevents the VLM from attending to only one frame per pair,
provides motion cues through consecutive frames one frame apart,
and avoids overlapping frame-index annotations by assigning
the same index to both frames in each pair.
An example is shown in Fig.~\ref{fig:case_sideswipe}.

\begin{algorithm}[t]
\caption{Motion-Guided Agentic Framework}
\label{alg:agentic_pipeline}
\begin{algorithmic}[1]
\Require Video $V$;
         masklet graph $D_1$;
         tracklet graph $D_3$;
         ledger $\mathcal{L}$
\Ensure Accident localization and understanding
\Statex \textbf{Notation:} $C,O,P$ are lists of track IDs $(\mathrm{id}_4)$.
\State $D_4\gets\Call{Copy}{D_3}$
\While{\textbf{true}}
  \State $C\gets\Call{MSTD}{D_4}\cup\Call{TOPR}{D_4}\cup\Call{TEOD}{D_4}$
  \State $O\gets\Call{GraphExpand}{C,\mathcal{L},D_3}$
  \State $P\gets\Call{QTRA}{O,D_4,\mathcal{L},D_1}$
  \State $(h,r,E)\gets\Call{ARLA}{P,V,D_4,\mathcal{L}}$
  \If{$h$} \Comment{Accident involving given IDs}
    \State \Return $r$ \Comment{AMR + AFL}
  \EndIf
  \State $O\gets\Call{AllIDs}{D_4}$ \Comment{Fallback 1}
  \State $P\gets\Call{QTRA}{O,D_4,\mathcal{L},D_1}$
  \State $(h,r,E)\gets\Call{ARLA}{P,V,D_4,\mathcal{L}}$
  \If{$h$}
    \State \Return $r$ \Comment{AMR + AFL}
  \EndIf
  \If{$E=\varnothing$} \Comment{No mask errors reported}
    \State $r\gets\Call{ForcedFullVideoARLA}{V,D_4,\mathcal{L}}$
    \State \Return $r$ \Comment{Fallback 2}
  \EndIf
  \State \Comment{ARLA marked mask errors in $\mathcal{L}$}
\EndWhile
\end{algorithmic}
\end{algorithm}

\paragraph{Accident Frame Localizer (AFL).}
Following a positive AMR judgment, AFL refines the coarse interval
to pinpoint the accident frame.
For two-vehicle accidents, this is the first frame of contact;
for single-vehicle accidents, it is the first frame of collision
with another object or departure from the roadway.
Its inputs include an annotated, highlighted full-frame clip
using the paired-frame strategy, an original ROI-cropped clip
with consecutive frames, and trajectory visualizations
restricted to the search interval.
The accident time is obtained from the corresponding
frame timestamp in the original MP4 file.
The accident location $(x,y)$ is defined as the center of the
smallest bounding rectangle enclosing the involved vehicles'
masks at the predicted accident frame.

\subsection{Iterative Agentic Execution and Fallbacks}
\label{sec:agentic_execution}

Algorithm~\ref{alg:agentic_pipeline} summarizes the agentic workflow.
We preserve the initial $\mathrm{id}_1$ and $\mathrm{id}_3$
graph structures, including their topology and mask data,
and initialize $\mathrm{id}_4$ as a copy of $\mathrm{id}_3$.
Subsequent updates modify the working $\mathrm{id}_4$ data
and shared ledger in place.
Each iteration regenerates and expands accident candidates,
passes them through QTRA, and invokes ARLA for accident reasoning.
A positive AMR judgment triggers AFL and terminates the procedure.

If the initial motion-guided pass finds no accident,
the first fallback processes all current tracks through
QTRA and ARLA. If no accident or mask error is reported,
the second fallback performs forced full-video accident reasoning.
\section{Experiments}
\label{sec:experiments}

\subsection{Experimental Settings}
\label{sec:experimental_settings}

\paragraph{Dataset and Evaluation Protocol.}
We evaluate our method on a 50-video subset of the ACCIDENT
benchmark~\cite{picek2026accident}, selected through stratified
sampling to preserve the proportions of video-quality levels
(\emph{excellent}, \emph{good}, \emph{fine}, \emph{poor},
and \emph{very poor}) and scene categories in the original dataset.
All methods and ablation variants use the same subset,
ground truth, and evaluation protocol.

We identified annotation errors in the original dataset,
as detailed in the supplementary material.
All experiments retain the original annotations
for fair comparison.

Following ACCIDENT~\cite{picek2026accident}, we report temporal
localization ($\mathcal{T}$), spatial localization ($\mathcal{S}$),
collision-type accuracy ($\mathcal{C}$), and their harmonic mean
$\mathrm{ACC}_{S}=\operatorname{HM}(\mathcal{T},\mathcal{S},\mathcal{C})$.

\paragraph{Implementation Details.}
We use \textbf{Qwen3.8-Max}~\cite{alibaba2026qwen38max}
as the VLM with reasoning effort set to \texttt{low}.
SAM3~\cite{carion2026sam3} is used for framewise segmentation
in PCS mode and VETR in PVS mode.

\paragraph{Compared Methods.}
We compare against two single-call VLM baselines and the
top-scoring method on the ACCIDENT benchmark.
\textbf{GLM-5V-Turbo}~\cite{glmvturbo2026} (thinking enabled)
and \textbf{Qwen3.8-Max}~\cite{alibaba2026qwen38max}
(reasoning effort: \texttt{low}) each predict accident time,
location, and collision type from video and text in a single call.
\textbf{Tatematsu et al.}~\cite{tatematsu2026multistage}
is the top-scoring ACCIDENT method.

\subsection{Main Results}
\label{sec:main_results}

\begin{table}[t]
    \centering
    \caption{Performance comparison on the same 50-video subset of ACCIDENT. $\mathcal{T}$, $\mathcal{S}$, and $\mathcal{C}$ denote temporal localization, spatial localization, and collision-type classification scores, respectively. $\mathrm{ACC}_{S}$ is their harmonic mean.}
    \label{tab:main_results}
    \setlength{\tabcolsep}{3.5pt}
    \footnotesize
    \resizebox{\columnwidth}{!}{%
    \begin{tabular}{lcccc}
        \hline
        Method & $\mathcal{T}$ & $\mathcal{S}$ & $\mathcal{C}$ & $\mathrm{ACC}_{S}$ \\
        \hline
        GLM-5V-Turbo~\cite{glmvturbo2026} & 0.6626 & 0.3329 & 0.5600 & 0.4763 \\
        Qwen3.8-Max~\cite{alibaba2026qwen38max} & 0.7830 & 0.4864 & 0.6400 & 0.6128 \\
        Tatematsu et al.~\cite{tatematsu2026multistage} & 0.7766 & 0.4505 & 0.6600 & 0.5973 \\
        \hline
        \textbf{Ours} & \textbf{0.9667} & \textbf{0.8762} & \textbf{0.7400} & \textbf{0.8506} \\
        \hline
    \end{tabular}%
    }
\end{table}

\paragraph{Comparison with baselines.}
As shown in Table~\ref{tab:main_results}, our method attains the highest score on all three tasks and achieves an overall $\mathrm{ACC}_{S}$ of $0.8506$ on the evaluated subset. This represents an absolute gain of $0.2378$ over the strongest baseline, direct Qwen3.8-Max ($0.6128$), and $0.2532$ over our reproduction of Tatematsu et al.~\cite{tatematsu2026multistage} ($0.5973$). The improvement is especially pronounced for temporal ($0.9667$) and spatial ($0.8762$) localization. Collision-type classification remains comparatively more challenging, with an accuracy of $0.7400$.

The lower spatial localization score may result from temporal
misalignment, particularly in close-up videos. An error of only
a few frames has limited impact on temporal localization but
can cause substantial vehicle displacement, affecting the
mask-based spatial localization.

Collision-type accuracy may be limited by AMR's coarse temporal
sampling, which can omit the actual collision frame and critical
visual cues about vehicle orientation. Reassessing collision
types during AFL's fine-grained frame analysis may improve accuracy.

\begin{figure*}[!t]
    \centering
    \begin{minipage}[t]{0.48\textwidth}
        \vspace{0pt}
        \centering
        \includegraphics[width=\linewidth]{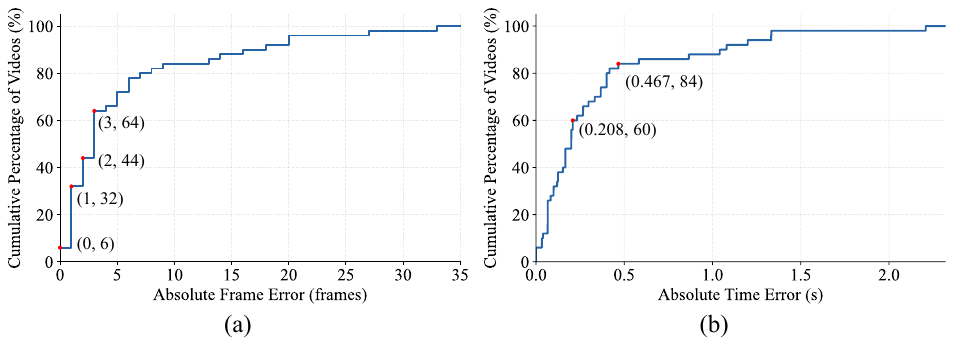}
        \captionof{figure}{Temporal localization errors on 50 ACCIDENT videos. ECDFs of absolute accident-frame error (a)~$|f_{\mathrm{pred}}-f_{\mathrm{GT}}|$ (frames) and accident-time error (b)~$|t_{\mathrm{pred}}-t_{\mathrm{GT}}|$ (seconds).}
        \label{fig:temporal_error_ecdf}
    \end{minipage}
    \hfill
    \begin{minipage}[t]{0.48\textwidth}
        \vspace{0pt}
        \centering
        \captionof{table}{Ablation study on the same 50 ACCIDENT videos. \emph{Traj. Vis.} denotes trajectory-visualization images.}
        \label{tab:ablation_results}
    \setlength{\tabcolsep}{4pt}
    \footnotesize
    \resizebox{\columnwidth}{!}{%
    \begin{tabular}{lcccc}
        \hline
        Configuration & $\mathcal{T}$ & $\mathcal{S}$ & $\mathcal{C}$ & $\mathrm{ACC}_{S}$ \\
        \hline
        w/o MSTD & 0.7375 & 0.6852 & 0.6000 & 0.6693 \\
        w/o TOPR & 0.8001 & 0.7395 & 0.6200 & 0.7118 \\
        w/o TEOD & 0.8859 & 0.8311 & 0.6800 & 0.7889 \\
        w/o GCE & 0.8773 & 0.8042 & 0.6600 & 0.7695 \\
        w/o QTRA & 0.8420 & 0.7863 & 0.6600 & 0.7548 \\
        w/o Traj. Vis. & 0.8180 & 0.7548 & 0.6400 & 0.7300 \\
        \hline
        \textbf{Full method} & \textbf{0.9667} & \textbf{0.8762} & \textbf{0.7400} & \textbf{0.8506} \\
        \hline
    \end{tabular}%
    }

    \end{minipage}
\end{figure*}

\begin{figure*}[!b]
    \centering
    \includegraphics[width=\textwidth]{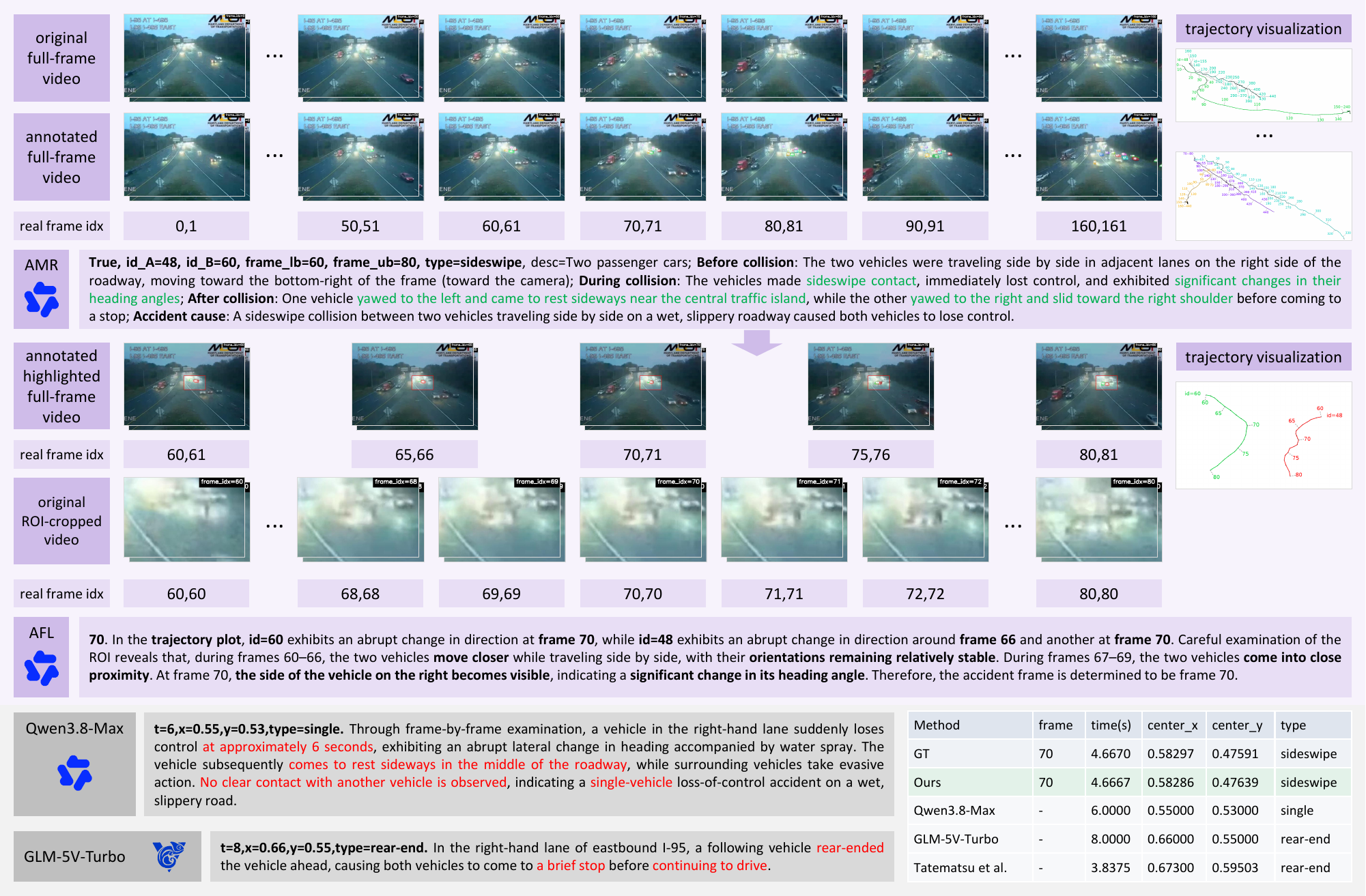}
    \caption{
    Case 1: Accident reasoning and frame-level localization
    in a sideswipe video labeled \emph{very poor} in image quality.
    Correct and incorrect VLM responses are marked in
    \textcolor{green!55!black}{green} and
    \textcolor{red}{red} text, respectively.
    \emph{Left} and \emph{right} in VLM descriptions refer to the camera view.
    }
    \label{fig:case_sideswipe}
\end{figure*}
\paragraph{Temporal Localization Errors.}
Figure~\ref{fig:temporal_error_ecdf} shows the ECDFs of absolute
localization errors in frames and seconds.
Exact frame localization is achieved in 6\% of videos,
while 32\%, 44\%, and 64\% are within 1, 2, and 3 frames,
respectively, with a maximum error of 33 frames.
In seconds, 60\% and 84\% are within $0.208\,$s and $0.5\,$s,
respectively, with a maximum error of $2.208\,$s.
These results demonstrate strong frame-level temporal
localization performance.

\subsection{Ablation Study}
\label{sec:ablation_study}

For \emph{w/o MSTD}, \emph{w/o TOPR}, and \emph{w/o TEOD},
we bypass the corresponding candidate-generation modules.
\emph{w/o GCE} disables Graph-Based Candidate Expansion,
using candidates directly from the three modules.
\emph{w/o QTRA} bypasses quality-aware gating and sends
selected tracks directly to VETR.
Finally, \emph{w/o trajectory visualization} removes
trajectory visualization images and related prompt instructions
from both AMR and AFL.

Table~\ref{tab:ablation_results} shows that all ablations
reduce performance across the three evaluation dimensions.
Removing MSTD, TOPR, TEOD, or GCE degrades performance,
highlighting the importance of complementary candidate cues
and graph-based expansion in directing VLM attention toward
potentially involved vehicles, especially distant small objects.
Removing quality-aware gating also causes a notable decline,
indicating the importance of preventing unreliable masks
and tracks from misleading VLM reasoning.
Finally, removing trajectory visualizations reduces performance,
demonstrating their value in supplementing motion details
missing between sampled frames and supporting fine-grained
vehicle interaction understanding.

Notably, even the weakest ablation ($\mathrm{ACC}_{S}=0.6693$)
outperforms both the direct Qwen3.8-Max baseline ($0.6128$)
and Tatematsu et al. ($0.5973$), demonstrating the robustness
of the overall framework.
The candidate-generation modules may provide overlapping
evidence; for example, a two-vehicle collision may trigger
both MSTD and TOPR.

\begin{figure*}[t]
    \centering
    \includegraphics[width=\textwidth]{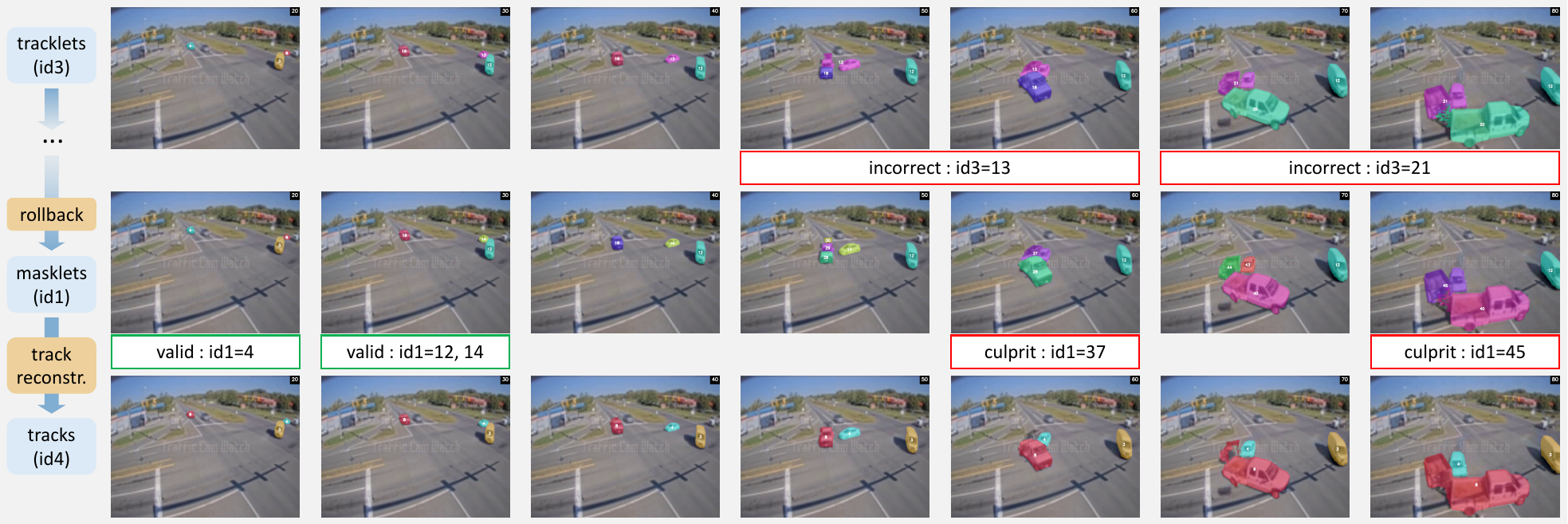}
    \caption{Case 2: Rollback and reconstruction of a problematic connected component.
    Frames $20$--$80$ are shown at a step of $10$ frames. Only masks and
    IDs associated with the problematic connected component are
    annotated; the component contains a passenger car, a pickup truck
    towing a trailer, and a van.}
    \label{fig:case_rollback}
\end{figure*}
\subsection{Case Study}
\label{sec:case_study}

\paragraph{Case 1.}
Figure~\ref{fig:case_sideswipe} illustrates a sideswipe collision
from a video rated \emph{very poor} in image quality.
The video contains 449 frames and is divided into three overlapping
intervals for window-wise reasoning:
$[0,160]$, $[140,300]$, and $[280,440]$.
MSTD identifies both collision-involved vehicles and vehicles
taking evasive action as accident candidates.

Before frame~82, the two involved vehicles (IDs~48 and~60)
are mostly affected by merged masks or prolonged missed detections.
Without our tracking and reconstruction methods, complete and
accurate mask annotations and trajectories would be unavailable,
making reliable accident understanding difficult for the VLM.

With reconstructed evidence, AMR identifies the sideswipe between
IDs~48 and~60 and narrows the collision to frames~$[60,80]$,
while AFL pinpoints frame~70.
In contrast, direct Qwen3.8-Max inference overlooks one vehicle
and incorrectly describes the other as stopping sideways
in the middle of the road.
Direct GLM-5V-Turbo inference incorrectly identifies
evasive vehicles as collision participants,
interpreting the accident as a rear-end collision.

\paragraph{Case 2.}
Figure~\ref{fig:case_rollback} illustrates how component-level
rollback recovers from merged masks and incorrect tracks
in a video rated \emph{very poor} in image quality.
The pickup truck and its trailer form a single vehicle unit.
Masklets $\mathrm{id}_1=37$ and $45$ contain merged masks
covering both the passenger car and the pickup truck's trailer.
These merged observations corrupt the results of
Connected-Component Disentanglement, yielding incorrect
tracklets, including $\mathrm{id}_3=13$ and $21$.

After AMR reports the mask inconsistency, QTRA rolls back the
entire affected component to its saved $\mathrm{id}_1$ representation.
Valid masklets ($\mathrm{id}_1\in\{4,12,14\}$) then serve as
anchors for verification and VETR.
The reconstructed tracks ($\mathrm{id}_4$) correctly separate
the three vehicles.

\section{Conclusion}
\label{sec:conclusion}

We propose a motion-guided agentic framework with reflective verification for traffic accident detection and understanding in low-quality surveillance videos. Integrating graph-based tracking, accident-candidate generation, quality-aware track repair, and coarse-to-fine VLM reasoning, it makes vehicle motion evidence explicit. Crucially, a bidirectional feedback loop uses reconstructed trajectories to support accident reasoning and detected mask errors to trigger rollback, repair, and renewed inference. Experiments on the ACCIDENT benchmark demonstrate the effectiveness of the proposed framework, with performance improvements over the evaluated baselines. Ablation studies further validate the effectiveness of its key components. 

\clearpage

\section*{LLM Usage Statement}
Qwen3.8-Max was used for accident reasoning and localization
in the proposed framework and as a direct-inference baseline.
GLM-5V-Turbo was used as an additional direct-inference baseline.
Qwen3-VL-32B-Instruct and Qwen3-VL-235B-A22B-Instruct
were used to reproduce the multi-stage VLM baseline
of Tatematsu et al.~\cite{tatematsu2026multistage}.
ChatGPT assisted with manuscript editing and language refinement,
while Claude Code assisted with code development.
The authors reviewed and verified the technical content,
implementations, and experimental results.

{
    \small
    \bibliographystyle{ieeenat_fullname}
    \bibliography{main}
}

\clearpage
\maketitlesupplementary

\providecommand{\idone}{\mathrm{id}_1}
\providecommand{\idtwo}{\mathrm{id}_2}
\providecommand{\idthree}{\mathrm{id}_3}
\providecommand{\idfour}{\mathrm{id}_4}
\providecommand{\IoMin}{\operatorname{IoMin}}
\providecommand{\IoU}{\operatorname{IoU}}
\providecommand{\LNIS}{\operatorname{LNIS}}
\providecommand{\LNDS}{\operatorname{LNDS}}
\providecommand{\adj}{\texttt{ADJ}}
\providecommand{\sep}{\texttt{SEP}}

\noindent{\large\bfseries\scshape Outline}\par\vspace{0.35em}
\begin{list}{}{%
  \setlength{\leftmargin}{1.45em}%
  \setlength{\rightmargin}{0pt}%
  \setlength{\topsep}{0pt}%
  \setlength{\partopsep}{0pt}%
  \setlength{\itemsep}{0.28em}%
  \setlength{\parsep}{0pt}%
}

\item \hyperref[sec:supp_algorithms]{\textcolor{cvprblue}{\S\,A}}
\textbf{Algorithmic Details} covers vehicle segmentation and
tracking, accident candidate generation, track reconstruction,
and visual-input preparation.
\item \hyperref[sec:supp_experiments]{\textcolor{cvprblue}{\S\,B}}
\textbf{Effectiveness across VLM Backbones} evaluates
the proposed framework through comparisons using
the same VLM backbone and experiments with an
alternative backbone.
\item \hyperref[sec:supp_limitations]{\textcolor{cvprblue}{\S\,C}}
\textbf{Limitations} discusses early accident-frame
localization when the contact surfaces are occluded
in two-dimensional video.
\item \hyperref[sec:supp_annotation]{\textcolor{cvprblue}{\S\,D}}
\textbf{Dataset Annotation Discrepancies} documents
inconsistent frame counts, timestamps, and ground-truth
accident-frame annotations in the ACCIDENT benchmark,
along with our proposed corrections.
\end{list}
\vspace{0.35em}

\appendix
\section{Algorithmic Details}
\label{sec:supp_algorithms}

This section provides further algorithmic details for
four parts of the framework. Vehicle segmentation and
tracking preprocesses framewise masks, constructs
masklet graphs, and disentangles them into tracklets.
Accident candidate generation identifies suspicious
vehicle motion and interactions, with further details
provided for Moving-to-Stationary Transition Detection
(MSTD) and TTC--Overlap Pairwise Ranking (TOPR).
Verification-Gated Exploration for Track Reconstruction
(VETR) reconstructs selected
tracks through bidirectional mask propagation. Finally,
visual-input preparation organizes temporal windows and
trajectory visualizations for VLM reasoning.

\subsection{Mask Preprocessing}
\label{sec:supp_preprocess}

\paragraph{Mask representation and spatial relationships.}
For each frame, a predicted binary mask is replaced by its
largest connected component if it is disconnected.
To reduce computation and storage, we store mask pixels within
their bounding boxes rather than in a full-frame dense array.
For two masks $A$ and $B$, let $|\cdot|$ denote pixel area and define
\begin{equation}
  c_{A\to B}=\frac{|A\cap B|}{|A|},\qquad
  c_{B\to A}=\frac{|A\cap B|}{|B|}.
  \label{eq:supp_containment}
\end{equation}
The spatial relationship is classified as \sep\ (separated),
\adj\ (spatially adjacent), \texttt{A\_IN\_B} (mask $A$
mostly contained in $B$), or \texttt{B\_IN\_A} (the reverse).
When bounding boxes are disjoint, a Manhattan-distance test
between the closest corners quickly rejects sufficiently distant
pairs as \sep. Otherwise, the containment ratios in
Eq.~\eqref{eq:supp_containment} determine the relationship:
\begin{equation}
\begin{aligned}
  c_{A\to B}\geq \tfrac12,\ c_{B\to A}<\tfrac12
  &\Rightarrow \texttt{A\_IN\_B},\\
  c_{A\to B}<\tfrac12,\ c_{B\to A}\geq\tfrac12
  &\Rightarrow \texttt{B\_IN\_A}.
\end{aligned}
\label{eq:supp_containment_rules}
\end{equation}
If both ratios exceed the threshold, the larger ratio determines
the containment direction. If neither does, a mask-boundary
distance test distinguishes \adj\ from \sep.

\paragraph{Iterative containment removal.}
Masks classified as contained are removed iteratively.
For instance, if $A$ is contained in $B$ and $B$ in $C$,
both $A$ and $B$ are removed, retaining the encompassing
observation $C$. The remaining adjacency relationships are
preserved for later cluster-count computation in component
disentanglement.

\subsection{Many-to-Many Mask Association}
\label{sec:supp_association}

Let $A$ be a mask in an earlier frame and $B$ a mask in a
later frame. An association is considered only if
\begin{equation}
  \IoMin(A,B)=\frac{|A\cap B|}{\min(|A|,|B|)}\geq\tfrac12.
  \label{eq:supp_iomin}
\end{equation}
For eligible associations, we then compute
\begin{equation}
 d_{\mathrm{gain}}=\frac{|B\setminus A|}{|A|},\qquad
 d_{\mathrm{loss}}=\frac{|A\setminus B|}{|B|}.
 \label{eq:supp_gain_loss}
\end{equation}
An edge is labeled \texttt{in} if $d_{\mathrm{gain}}>1/2$,
\texttt{out} if $d_{\mathrm{loss}}>1/2$, and otherwise
\texttt{eq}. It can be shown that, under
Eq.~\eqref{eq:supp_iomin}, the two conditions
$d_{\mathrm{gain}}>1/2$ and $d_{\mathrm{loss}}>1/2$
cannot hold simultaneously.

A short detection-history buffer permits associations across
one or two missing frames. Following initial matching,
all outgoing edges of a branching node are marked
\texttt{out}, and all incoming edges of a merging node are
marked \texttt{in}. An \texttt{eq} edge carries the same
masklet ID ($\idone$) across frames; an
\texttt{in}/\texttt{out} transition starts a new masklet and
preserves the typed link. The result is a directed graph of
masklets that preserves splitting and merging information.

\subsection{Motion-Based Masklet Stitching}
\label{sec:supp_stitching}

The masklet graph from the preceding stage may still
contain disconnected observations of the same vehicle.
This stage adds motion-verified \texttt{stitch} edges
before component disentanglement.

\paragraph{Main exploration.}
Throughout this supplementary material, forward and backward
exploration refer to increasing and decreasing frame indices,
respectively. The head and tail of a masklet denote its
earliest and latest observations, respectively.
Both endpoints maintain a visited flag.
A masklet spanning at least three frames may initiate backward
exploration if its head is unvisited and has no incoming edge,
or forward exploration if its tail is unvisited and has no
outgoing edge.
We estimate local motion from the three observations
nearest the active endpoint and extrapolate the terminal
mask in the current exploration direction.
We then test other masklet endpoints for
motion-consistent overlap.
If the translated mask satisfies $\IoMin\geq1/2$, a
\texttt{stitch} edge connects the masklets; exploration then
continues from the newly attached endpoint. The motion
extrapolation permits a gap of at most three frames.

\paragraph{Hypothesis and verification for short masklets.}
One- or two-frame masklets cannot by themselves provide
the same reliable motion estimate. Instead, we provisionally
pair short masklets, verify the implied motion, and then run
the main bidirectional procedure on an accepted pair.
Four length combinations are considered:
$1+1$, $1+2$, $2+1$, and $2+2$.
A $1+1$ hypothesis must also match a third mask observation;
$1+2$ and $2+1$ can be accepted based on internal motion
consistency. A $2+2$ hypothesis is checked in both reduced
forms ($1+2$ and $2+1$) and accepted if either passes.
This stage can join distant, small-object observations even
when individual masklets last only one or two frames.

\subsection{Connected-Component Disentanglement}
\label{sec:supp_disentanglement}

This stage groups masklets within each connected
component into tracklets. Framewise cluster-count
sequences identify candidate seed masklets, from which
the final seeds are selected using reachability-based MIS.
Multi-source propagation then assigns tracklet IDs,
followed by component-level self-checks and global
ID assignment.

\begin{figure}[t]
  \centering
  \includegraphics[width=\columnwidth]{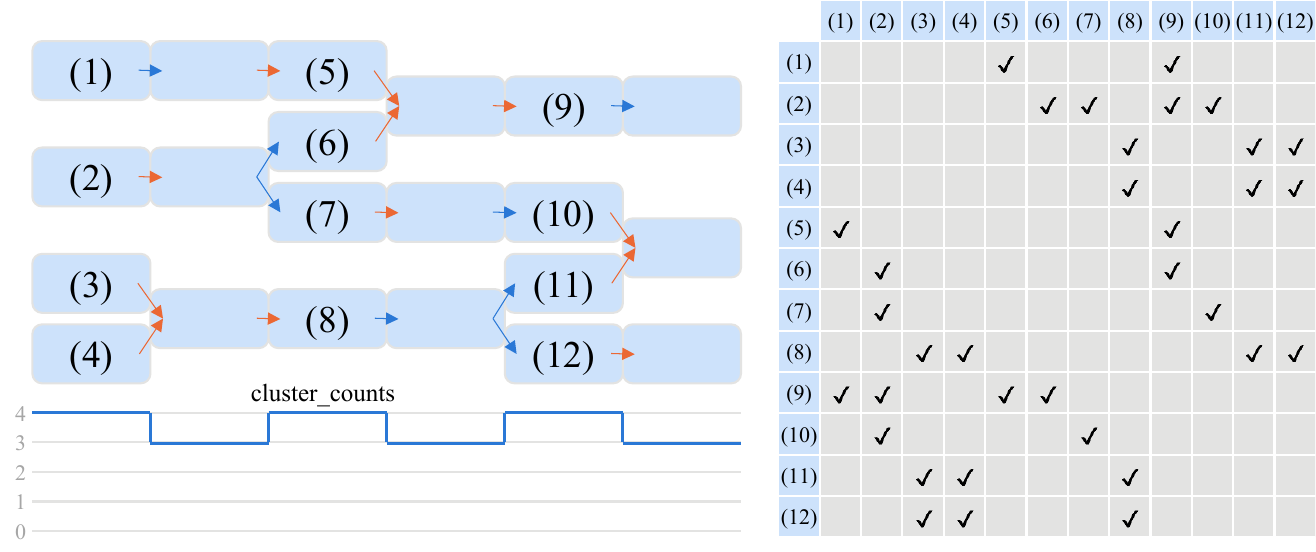}
  \caption{Illustration of seed selection by reachability and a maximum
  independent set (MIS). Left: a masklet graph and its cluster-count
  sequence; right: the corresponding pairwise reachability matrix.
  Each numbered node denotes a candidate masklet. In this example,
  $(1,5)$ and $(7,10)$ are twin-node pairs. Multiple optimal seed
  sets exist, including $\{3,4,5,6,7\}$ and
  $\{5,6,7,11,12\}$.}
  \label{fig:supp_mis}
\end{figure}

\paragraph{Framewise cluster-count sequence.}
We process each connected component of the masklet graph
separately, treating edges as undirected for component
membership. Within each frame, adjacent masks belong to
the same spatial cluster. Let $K_f$ denote the number of
clusters in frame $f$ belonging to the component. The
sequence $\{K_f\}$ provides evidence about how many vehicles
are distinguishable at different times, but its maximum need
not equal the true number of vehicles because distinct cars
may be merged or remain adjacent.

\paragraph{Peak frames and candidate seed masklets.}
We find locally maximal plateaus in $\{K_f\}$ and smooth
away peaks that are too short. Every frame on a retained
peak plateau is a candidate frame. An isolated single-mask
cluster directly contributes its masklet as a candidate;
for a multi-mask cluster we select the longest constituent
masklet. These steps form a candidate set $\mathcal{U}$
without requiring all vehicles to be simultaneously separated
in any single frame.

\paragraph{Reachability Matrix and MIS-Based Seed Selection.}
For candidates $u_i,u_j\in\mathcal{U}$, define the symmetric
binary relation
\begin{equation}
 R_{ij}=\mathbb{I}\!\left[
   u_i\leadsto u_j\ \lor\ u_j\leadsto u_i
 \right],\qquad i\neq j,
 \label{eq:supp_reachability}
\end{equation}
where $\leadsto$ denotes a directed path in the masklet
graph, with edges oriented from earlier to later frames.
Thus, two candidates are related if either is reachable
from the other along a directed path.
We form an undirected reachability graph in which
$R_{ij}=1$ indicates that candidates $i$ and $j$ should not
both be selected as distinct vehicle seeds.

We first collapse \emph{twin nodes}: two mutually reachable
candidates whose reachability relations to all other
candidates are identical. Each twin class is represented by
a supernode for the independent-set search. We then find a
maximum independent set (MIS) of pairwise non-reachable
candidate representatives. Each selected representative
initializes a distinct vehicle tracklet. As shown in
Fig.~\ref{fig:supp_mis}, nodes $(1,5)$ and $(7,10)$ form
twin pairs. The MIS need not be unique; both
$\{3,4,5,6,7\}$ and $\{5,6,7,11,12\}$ are valid maximum
solutions in the illustrated example.

\paragraph{Multi-source propagation and merge/split resolution.}
We assign one tentative $\idtwo$ to each seed and propagate
IDs through the component via multi-source BFS in both
temporal directions. 
When propagation paths meet at a
merged node, we identify their lowest common ancestor
(LCA) in the DAG and resume propagation from the branches formed after the merge.
The output preserves
the corresponding \texttt{in} and \texttt{out} edges.
When multiple input $\idone$ masks map to the same $\idtwo$
at a frame, their pixelwise union becomes that tracklet's
mask for the frame.

\begin{figure*}[p]
  \centering
  \includegraphics[width=\textwidth]{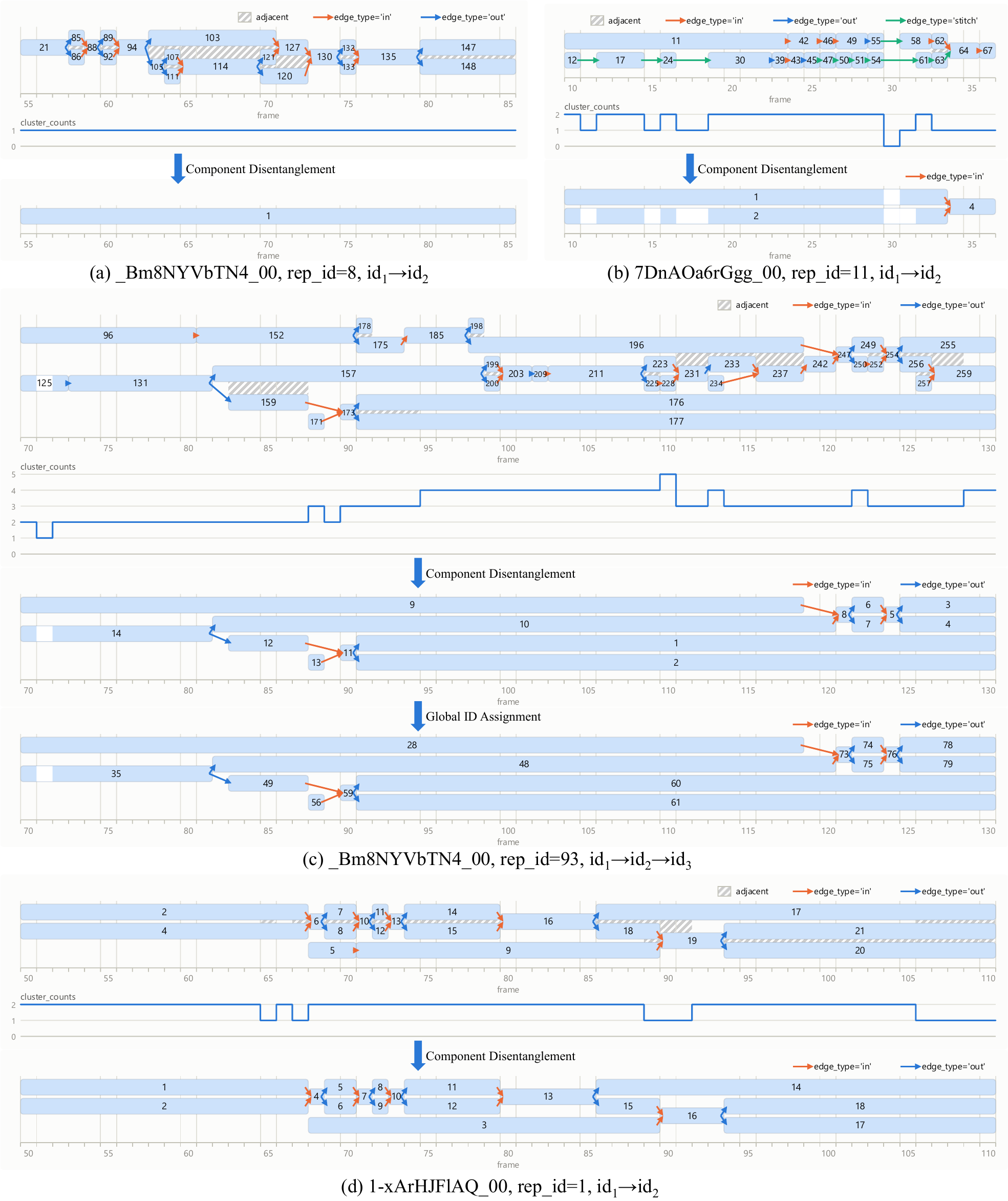}
\caption{Four connected-component disentanglement examples.
The video identifiers shown in (a)--(d) are filenames
without the \texttt{.mp4} extension.}
  \label{fig:supp_component_cases}
\end{figure*}
\clearpage

\paragraph{Component-level self-checks.}
Before accepting the result, we test three conditions:
(i)~\emph{spatial consistency}: the masks of one new tracklet
must not remain mutually non-adjacent over consecutive frames;
(ii)~\emph{area continuity}: consecutive masks assigned the
same tracklet should not exhibit abrupt area-ratio changes;
and (iii)~\emph{temporal ordering}: for each output edge,
all frames of the source masklet must precede those of the
destination masklet. A failed check sets
\texttt{error=True} for the affected component in the shared
ledger.
After local $\idtwo$ assignment, each
$(\mathrm{rep\_id},\idtwo)$ pair is assigned a unique
video-global tracklet ID ($\idthree$).

\paragraph{Representative disentanglement cases.}
Figure~\ref{fig:supp_component_cases} displays masklet or tracklet graphs
over selected frame ranges before and after disentanglement.
Case~(a) contains one vehicle affected by fragmented and
nested masks; grouping the associated observations and
unioning per-frame masks yields a single tracklet.
Case~(b) shows a distant, high-speed rear-end collision at
night in a video rated \emph{very poor}, where motion-based
masklet stitching supplies otherwise missing associations.
Case~(c) is taken from the sideswipe video of Case~1 in the
main paper: masklets for the involved vehicles interact
with those of surrounding vehicles through complex merging
structures. In particular, the tracklet later indexed
$\idthree=48$ has severe fragmentation and masklet
interruptions over frames $99$--$120$, partly caused by
abrupt changes in mask area due to mask leakage.
Before frame $82$, the involved vehicles are mostly
represented by merged masks or subject to prolonged missed
detections, leaving only sparse short masklets;
VETR is therefore required to reconstruct usable tracks.
Finally, Case~(d) illustrates that $\max_f K_f$ can be
smaller than the number of vehicles in a connected component,
motivating the MIS-based seed selection step.

\subsection{Moving-to-Stationary Transition Detection (MSTD)}
\label{sec:supp_mstd}
We smooth each vehicle's trajectory with a five-segment
sampled mean filter, then divide the trajectory at heading
changes of at least $45^{\circ}$ and at the endpoints of
zero-length segments. Segments with sufficient duration and
motion magnitude are labeled moving; very
short segments are labeled stationary, while
ambiguous segments retain an uncertain state. A subsequent
state-sequence pass resolves uncertain states based on
agreement between neighboring states. For each stationary
segment, repeated positions or intersections/overlaps among
trajectory segments indicate \emph{strict stationarity};
otherwise it is treated as non-strict stationarity.
MSTD selects tracks with a moving-to-strictly-stationary
transition without relying on a fixed speed threshold,
improving robustness and generalizability.

\subsection{TTC--Overlap Pairwise Ranking (TOPR)}
\label{sec:supp_topr}
For a pair of vehicles $(i,j)$ and each frame $f$ where both
are represented, let $M_{i,f}$ and $M_{j,f}$ denote their
masks and $\hat{\mathbf v}_{i,f}$ and
$\hat{\mathbf v}_{j,f}$ their estimated displacements per
frame. Define translated masks
\begin{equation}
 M_{i,f}(\tau)=M_{i,f}+\tau\hat{\mathbf v}_{i,f},\quad
 M_{j,f}(\tau)=M_{j,f}+\tau\hat{\mathbf v}_{j,f}.
 \label{eq:supp_translated_masks}
\end{equation}
where addition denotes translation of all pixel
coordinates in the mask.
The time-to-collision estimate is the first future integer
frame shift that produces a predicted overlap:
\begin{equation}
 T_f^{ij}=\min\!\left\{\tau\in\mathbb{Z}_{\geq0}:\,
  |M_{i,f}(\tau)\cap M_{j,f}(\tau)|>0\right\}.
 \label{eq:supp_ttc}
\end{equation}
If the projected motion strips do not intersect, the pair
can be rejected before this search. For efficient strip
intersection testing, we decompose strips into triangles
and use the separating axis theorem (SAT).

After the first overlap, we locate the first later shift
at which the predicted masks cease overlapping. Assuming
approximately unimodal overlap across the intervening
shifts, ternary search estimates
\begin{equation}
 U_f^{ij}=\max_{\tau\in[T_f^{ij},\,T_{\mathrm{end},f}^{ij}]}
 \IoMin\!\left(M_{i,f}(\tau),M_{j,f}(\tau)\right).
 \label{eq:supp_iominmax}
\end{equation}
For ordered frame indices $f_1<\cdots<f_n$, each candidate
pair yields two aligned sequences, one for TTC and one for
maximum predicted overlap:
\begin{equation}
 \mathbf T^{ij}=(T_{f_1}^{ij},\dots,T_{f_n}^{ij}),\quad
 \mathbf U^{ij}=(U_{f_1}^{ij},\dots,U_{f_n}^{ij}).
 \label{eq:supp_pair_sequences}
\end{equation}
Pairs that fail preliminary collision-plausibility tests,
including a sufficiently small minimum TTC, are removed.

\paragraph{Two-stage LNIS--LNDS scoring.}
Let $G=(g_1,\ldots,g_p)$ denote the frame indices of a
longest non-increasing subsequence (LNIS) of $\mathbf T^{ij}$:
\begin{equation}
 g_1<\cdots<g_p,\quad
 T_{g_1}^{ij}\geq\cdots\geq T_{g_p}^{ij},\quad
 p=|\LNIS(\mathbf T^{ij})|.
 \label{eq:supp_lnis}
\end{equation}
We extract the corresponding maximum-overlap values
$\mathbf U_G=(U_{g_1}^{ij},\ldots,U_{g_p}^{ij})$
and assign linearly increasing position weights
$w_m=(m-1)/(p-1)$ for $m=1,\ldots,p$, with $p\geq2$.

We then find the longest non-decreasing subsequences (LNDS)
of $\mathbf U_G$. Among equally long solutions, we select
the one with the highest sum of position weights:
\begin{equation}
 J^*=\arg\max_{J\in\mathcal J_{\mathrm{LNDS}}}
 \sum_{m\in J}w_m,
 \label{eq:supp_lnds}
\end{equation}
where $\mathcal J_{\mathrm{LNDS}}$ is the set of all
longest valid LNDS, represented by their position indices
in $\mathbf U_G$. Both subsequence searches constrain
the maximum gap between selected frame indices,
allowing limited non-monotonic fluctuations without
excessively large temporal gaps.

The three ranking features are
\begin{equation}
 \begin{aligned}
 s_1^{ij}&=p,\\
 s_2^{ij}&=\sum_{m\in J^*}w_m,\\
 s_3^{ij}&=\max_{m\in J^*}U_{g_m}^{ij}.
 \end{aligned}
 \label{eq:supp_topr_features}
\end{equation}
Here $s_1$ is \texttt{TTC\_LNIS\_len}, $s_2$ is the
recency-weighted \texttt{iomin\_LNDS\_w\_len}, and $s_3$
is \texttt{iomin\_LNDS\_max}. Their weighted combination
ranks vehicle \emph{pairs}, from which the top-$k$ pairs
supply accident candidates.

\subsection{Verification-Gated Exploration for Track Reconstruction (VETR)}
\label{sec:supp_vetr}

VETR uses bidirectional SAM3 mask propagation to
stitch tracklets disconnected due to merged masks or
prolonged missed detections. It also deletes incorrect
tracklets, including those composed of merged masks.
Periodic verification limits erroneous propagation
when vehicles become stationary or difficult to
observe, preventing spurious mask jitter or drift.

\paragraph{Bidirectional exploration.}
VETR processes a requested tracklet ID, exploring both
later and earlier frames with SAM3 mask propagation. The
following describes forward exploration; the reverse
procedure exchanges temporal directions.
Let $A$ be the
propagated mask at the current frame. Candidate tracklet
heads $B$ satisfy $\IoMin(A,B)\geq 1/2$. A candidate with
$\IoU(A,B)<1/2$ is rejected and its entire associated
tracklet is marked \texttt{del} in the ledger. If a candidate
remains, VETR takes the one with highest IoU, stitches it
to the active track, marks the confirmed association
\texttt{conf}, and resumes from the appended endpoint.
Otherwise $A$ is appended as a new propagated observation,
and the propagation counter is incremented.

\paragraph{Periodic verification and truncation.}
Unreliable mask propagation can occur in several scenarios.
For example, backward propagation may trace a vehicle
approaching the camera back into the headlight glare from
which it emerged. Forward propagation may follow a
vehicle moving away from the camera until it becomes
indistinct. Both scenarios can cause spurious mask jitter.

VETR periodically verifies newly propagated masks
using three checks:
(i)~strict stationarity detected by the corresponding
MSTD module,
(ii)~consecutive frames in which all pixels within the
propagated mask are black in the MOG2 foreground mask,
 and
(iii)~persistent spatial disconnection between propagated
masks in consecutive frames.
If any check fails, VETR identifies the earliest invalid
propagated mask, removes it and all subsequent propagated
masks in the current direction, and stops exploration in
that direction. After both directions are processed, SAM3
propagation fills missing frames within the accepted track.

\subsection{Temporal Windows and Trajectory Visualization}
\label{sec:supp_visualization}

This stage prepares visual inputs for AMR and AFL.
Temporal windows control the number of sampled frames
while preserving overlap at window boundaries, and
trajectory visualizations provide vehicle motion and
frame-index information for VLM reasoning.

\paragraph{Temporal window construction.}
For original frame rate $f_{\mathrm{org}}$ and target sampled
rate $f_{\mathrm{ex}}$, the nominal integer sampling stride is
\begin{equation}
 s=\operatorname{round}\!\left(\frac{f_{\mathrm{org}}}{f_{\mathrm{ex}}}\right).
 \label{eq:supp_window_stride}
\end{equation}
A single global grid $\{ks\}$ is used throughout the video.
Each window contains no more than
\texttt{FRAME\_NUM\_MAX} sampled frames, and adjacent
windows share exactly \texttt{OVERLAP\_FRAME\_NUM}
sampled frames. We first minimize the number of windows
and then balance the sampled-frame counts across them.
If the nominal stride permits a single under-filled window,
it can be reduced to use more frames without exceeding the
frame limit.
This construction limits the number of input frames,
maintains overlap between adjacent windows to avoid
missing accidents near window boundaries, and ensures
a consistent sampling stride throughout the video.

\paragraph{Color-consistent trajectory visualization.}
For each vehicle, the rendered trajectory, track-ID text,
frame-index labels, and mask annotations use the same color,
facilitating cross-modal correspondence in AMR and AFL.
Frame-index spacing in the trajectory rendering follows the
sampled-video stride. AMR receives the trajectory for the
\emph{entire} video, allowing trajectories outside the current
reasoning window to contextualize a local event; AFL
receives the interval-restricted trajectory matching its
fine-grained frame search.

We assign overlapping vehicle trajectories to
separate visualization images through a minimum
graph-coloring formulation, minimizing the number of images
subject to non-overlap constraints.

To avoid excessive frame-index labels around stationary
vehicles, we use the stationarity detection module of
MSTD. When black trajectory markers cluster over frames
$[X,Y]$, a single \texttt{X$\sim$Y} label is placed at
the position of frame $X$ instead of labeling each frame.
Label leader lines are placed using the opposite
extension of the local angle bisector, while numeric labels
are repositioned to avoid collisions. Line thickness,
font size, and output image resolution are adjusted jointly
for legibility at the VLM's eventual input size.

\clearpage

\section{Effectiveness across VLM Backbones}
\label{sec:supp_experiments}

\begin{table*}[!t]
\centering
\caption{Performance comparison across methods and VLM backbones
on the same 50-video subset of ACCIDENT.
$\mathcal{T}$, $\mathcal{S}$, and $\mathcal{C}$ denote
temporal localization, spatial localization, and
collision-type classification scores, respectively.
$\mathrm{ACC}_{S}$ is their harmonic mean.
Results marked with $\dagger$ are additional experiments;
the remaining results are reproduced from
Table~\ref{tab:main_results} of the main paper.}
\label{tab:supp_extended_comparison}
\renewcommand{\arraystretch}{1.15}
\setlength{\tabcolsep}{6pt}
\small
\begin{tabular}{@{}llcccc@{}}
\toprule
Method & VLM Backbone
& $\mathcal{T}$ & $\mathcal{S}$ & $\mathcal{C}$
& $\mathrm{ACC}_{S}$ \\
\midrule
Single-pass
& GLM-5V-Turbo~\cite{glmvturbo2026}
& 0.6626 & 0.3329 & 0.5600 & 0.4763 \\
Single-pass
& Qwen3.8-Max~\cite{alibaba2026qwen38max}
& 0.7830 & 0.4864 & 0.6400 & 0.6128 \\
\midrule
Tatematsu et al.~\cite{tatematsu2026multistage}
& Qwen3-VL-32B + 235B (ensemble)~\cite{bai2025qwen3vl}
& 0.7766 & 0.4505 & 0.6600 & 0.5973 \\
Tatematsu et al.~\cite{tatematsu2026multistage}
& Qwen3.8-Max~\cite{alibaba2026qwen38max}$^{\dagger}$
& 0.8897 & 0.6604 & 0.6600 & 0.7223 \\
\midrule
Ours
& Qwen3.8-27B$^{\dagger}$
& 0.8936 & 0.7534 & 0.6800 & 0.7659 \\
\textbf{Ours}
& Qwen3.8-Max~\cite{alibaba2026qwen38max}
& \textbf{0.9667} & \textbf{0.8762}
& \textbf{0.7400} & \textbf{0.8506} \\
\bottomrule
\end{tabular}
\end{table*}

To further assess the effectiveness of the proposed
framework and its
generalizability across VLM backbones, we conduct two
additional experiments: evaluating the multi-stage VLM
pipeline of Tatematsu et al.~\cite{tatematsu2026multistage}
using Qwen3.8-Max and evaluating our framework using
Qwen3.8-27B.
In the original method of Tatematsu et al.,
the same multi-stage pipeline is executed independently
with Qwen3-VL-32B and Qwen3-VL-235B.
The temporal and spatial predictions are then combined
using a weighted average with a 9:1 ratio, while the
collision-type prediction is taken from the 32B model.
When using Qwen3.8-Max, we execute the same pipeline
only once, without model-scale ensembling.
Both experiments follow the same evaluation
protocol as the main paper, using the identical 50-video
subset of ACCIDENT~\cite{picek2026accident}.

As shown in Table~\ref{tab:supp_extended_comparison},
under the same Qwen3.8-Max backbone, the multi-stage
pipeline of Tatematsu et al. achieves
an $\mathrm{ACC}_{S}$
of 0.7223, improving upon the reproduced result of 0.5973
using its original VLM ensemble.
Nevertheless, our framework outperforms this
strengthened baseline across all three evaluation dimensions,
achieving an absolute $\mathrm{ACC}_{S}$ gain of 0.1283.
These results further support the effectiveness of the
proposed framework when controlling for the choice
of VLM backbone.

Moreover, our framework achieves an $\mathrm{ACC}_{S}$
of 0.7659 with the smaller Qwen3.8-27B model,
outperforming both direct Qwen3.8-Max inference (0.6128)
and the multi-stage pipeline of Tatematsu et al. using
Qwen3.8-Max (0.7223) across all three evaluation dimensions.
Despite the reduced model size, the proposed framework
maintains strong performance by integrating
motion-guided accident candidate generation,
bidirectional track--VLM reasoning and refinement,
and
trajectory-augmented coarse-to-fine reasoning. 
These results further support the effectiveness of the
framework and its generalizability across VLM backbones.

\section{Limitations}
\label{sec:supp_limitations}

\begin{table*}[!t]
\centering
\caption{11 identified accident frame--timestamp inconsistencies
in ACCIDENT. Video filenames omit the \texttt{.mp4} extension.
Arrows indicate changes from the original annotations to the proposed corrections.
The PTS column gives the proposed accident time as an exact
fraction of seconds; the last column gives the MP4 time base.}
\label{tab:supp_pts_corrections}
\renewcommand{\arraystretch}{1.18}
\setlength{\tabcolsep}{6pt}
\small
\begin{tabular}{@{}lcccl@{}}
\toprule
Video filename & Accident frame & Accident time (s) & PTS (s) & Time base \\
\midrule
\texttt{7AFnEpBVrr4\_00}     & 180         & $6.267\to6.300$    & $63/10$         & $1/15360$ \\
\texttt{PQHiBa179Ew\_00}     & 168         & $5.567\to5.600$    & $28/5$          & $1/15360$ \\
\texttt{g59nWt3t9ZM\_00}     & 13          & $2.250\to2.333$    & $7/3$           & $1/12288$ \\
\texttt{UCNyjybsbiU\_00}     & 37          & $2.500\to2.533$    & $38/15$         & $1/15360$ \\
\texttt{08gvKdY9xj4\_00}     & 38          & $2.500\to2.533$    & $38/15$         & $1/15360$ \\
\texttt{fIwRdglX1WE\_00}     & 36          & $1.200\to1.233$    & $37/30$         & $1/15360$ \\
\texttt{wHixrZXgXRI\_00}     & 66          & $2.448\to2.483$    & $72/29$         & $1/14848$ \\
\texttt{c\_u8oPMBGEI\_02}    & 56          & $3.9039\to3.937$   & $59059/15000$   & $1/15000$ \\
\texttt{9DRFJxKHc6g\_3\_00} & 64          & $2.936267\to2.970$ & $89089/30000$   & $1/30000$ \\
\texttt{fy1ZkNZQhWA\_03}     & $24\to25$  & $1.667$            & $5/3$           & $1/12288$ \\
\texttt{wScVipt0pWk\_15\_00}& 22          & $1.080\to1.120$    & $28/25$         & $1/12800$ \\
\bottomrule
\end{tabular}
\end{table*}

A failure mode can occur when the physical contact
surface between two vehicles is hidden by their bodies or
the camera viewpoint. The VLM may interpret the first
frame at which the vehicles' \emph{two-dimensional image
projections} overlap as physical contact, even though
this does not establish a collision in three-dimensional
space. The resulting collision-frame estimate may be too
early, while the actual collision may occur later, as
indicated by a sudden change in vehicle heading or pose.

\begin{figure}[t]
  \centering
  \includegraphics[width=\columnwidth]{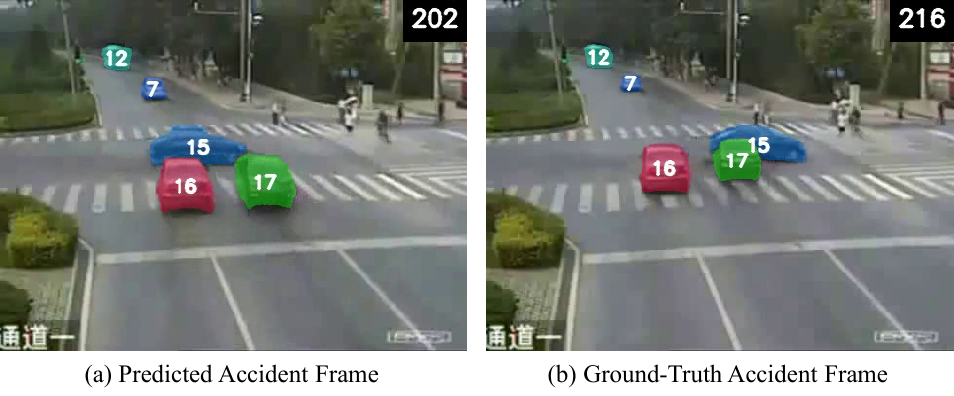}
  \caption{T-bone collision with an occluded contact surface
between vehicles 15 and 17 at an intersection. (a) The predicted frame (202) coincides with
  the first visible overlap of their 2D image projections.
  (b) The annotated ground-truth frame (216) is supported by a
  subsequent abrupt heading change of vehicle 15.}
  \label{fig:supp_occluded_impact}
\end{figure}

Figure~\ref{fig:supp_occluded_impact} illustrates such a
T-bone collision involving vehicles 15 and 17. The
predicted accident frame is 202, whereas the annotated
reference frame is 216. At frame 202, the vehicles appear
to overlap in the image plane but are not yet demonstrably
in physical contact. The sudden change in vehicle 15's
orientation supports the later collision frame. Explicitly
prompting the VLM to distinguish projected overlap from
physical contact, and to consider heading or pose changes,
does not always eliminate the ambiguity.
These observations suggest that current VLMs may still struggle to infer 3D interaction dynamics and fine-grained motion cues from 2D visual evidence.

\section{Dataset Annotation Discrepancies}
\label{sec:supp_annotation}

We inspected metadata and videos in the public
ACCIDENT benchmark~\cite{picek2026accident} and identified
three classes of annotation discrepancies. For fair
comparison with the baselines, all experiments retain
the original annotations.

\subsection{Total-Frame-Count Metadata}
\label{sec:supp_framecount}

The annotated total-frame count does not always agree with
the number of frames decoded from the corresponding MP4.
For many videos the metadata is short by one frame. The
largest observed absolute discrepancy is 34 frames; the
remaining discrepancies are within five frames in absolute
value.
A method that directly trusts the annotated frame count
may encounter runtime errors.

\subsection{Accident Frame--Timestamp Inconsistency}
\label{sec:supp_pts}

For 11 videos, the supplied accident frame and accident time
are not mutually consistent with the original MP4
presentation timestamps (PTS). 
We inspected the original videos to determine whether
the annotated frame or time should be revised based on
visual accident evidence, such as the first frame of
physical contact.
Table~\ref{tab:supp_pts_corrections} records the
original values and our proposed revisions. Ten cases
retain their original accident frame but adjust the recorded
accident time to the PTS of that frame, rounded to three
decimal places. One case (\texttt{fy1ZkNZQhWA\_03})
retains the original time but shifts the accident-frame index
from 24 to 25 after visual inspection.

\subsection{Visually Questionable Accident-Frame Labels}
\label{sec:supp_visual_gt}

A small number of videos contain visually questionable
accident-frame annotations that appear
earlier or later than the actual collision. We present
two representative examples below.

\paragraph{\texttt{2U2gPpmCg\_o\_00}.}
The original accident-frame label is 103. A vehicle loses
control on a highway, veers to the right, and collides
with the roadside guardrail.
Frame 100 is the first frame showing guardrail deformation,
indicating physical contact between the vehicle and the guardrail.
Frame 100 is therefore a more plausible accident frame.

\paragraph{\texttt{3Xd6PxEvbNk\_11\_00}.}
The original accident-frame label is 43 for a T-bone
collision between a passenger car and a truck at an
intersection. Visual inspection indicates that the vehicles
have not yet made contact at that frame. The passenger car's
first abrupt pose change indicates frame 50 as the
collision frame. We also observed an unusual timestamp
interval of about 1.97 seconds between frame indices
2 and 3.

\section*{LLM Usage Statement}

In addition to the model usage disclosed in the main paper,
Qwen3.8-27B was used as an alternative VLM backbone in
the proposed framework, and Qwen3.8-Max was used to
evaluate the multi-stage VLM pipeline of
Tatematsu et al.~\cite{tatematsu2026multistage}
in the supplementary experiments.

\end{document}